\documentclass{amsart}
\usepackage{amsmath,amscd,amssymb,amsfonts,mathtools,enumerate}
\usepackage[expansion=false]{microtype}
\usepackage{booktabs,graphicx,array}
\usepackage[hidelinks]{hyperref}
\hypersetup{pdftitle={A 2-closed permutation group with nonuniversal first-order invariant networks},
pdfauthor={Ambrus P\'al}}
\numberwithin{equation}{subsection}
\theoremstyle{plain}
\newtheorem{conj}[subsection]{Conjecture}
\newtheorem{thm}[subsection]{Theorem}

\newtheorem{lemma}[subsection]{Lemma}

\theoremstyle{definition}
\newtheorem{defn}[subsection]{Definition}
\newtheorem{notn}[subsection]{Notation}
\newtheorem{cont}[subsection]{Contents}
\newtheorem{ackn}[subsection]{Acknowledgement}
\theoremstyle{remark}
\newtheorem{rem}[subsection]{Remark}
\newcommand{\R}{\mathbb R}

\newcommand{\id}{\operatorname{id}}

\begin{document}
\title{A $2$-closed permutation group with nonuniversal first-order invariant networks}
\author{Ambrus P\'al}
\date{November 12, 2026.}
\address{Mathematical Institute, E\"otv\"os Lor\'and University,
1117 Budapest, P\'azm\'any P\'eter s\'et\'any 1/C, Hungary; \newline \hspace*{4mm} 
Department of Mathematical Sciences, UAEU,  UAE}
\email{ambrus.pal@ttk.elte.hu}
\begin{abstract} We give a counterexample to a conjecture of Maron--Fetaya--Segol--Lipman on the universality of certain neural networks. More precisely let $G\cong S_6$ act on the $15$ unordered pairs of a six-element set. We show that this permutation group is $2$-closed, but every first-order $G$-invariant neural network, with arbitrary activation function, identifies the edge indicator vectors of a six-cycle and two disjoint triangle graphs. Since these vectors can be separated by a $G$-invariant cubic polynomial, we get that the latter cannot be approximated arbitrarily well by such neural networks. 
\end{abstract}
\maketitle
\pagestyle{myheadings}
\markboth{Ambrus P\'al}{A nonuniversal $2$-closed permutation group}

\section{Introduction}\label{sec:introduction}

\begin{defn} Let $G\leq S_n$ be an arbitrary permutation group. Then we let $G$ act on $\R^n$ by permuting coordinates, that is, for every $\underline x=(x_1,\ldots,x_n)\in\mathbb R^n$ we have:
$$(g\underline x)_i=\underline x_{g^{-1}(i)}.$$
We say that a function $f:\R^n\to\R$ is $G$-invariant if  $f(g x)=f(x)$ for all $g\in G$.
\end{defn}

\begin{defn}\label{def:first-order}
Let \(n\geq 1\) and \(G\leq S_n\). For a positive integer \(c\), set
\(V_c=(\R^n)^c\) and write its elements as \(\underline z=(z_{i,a})\), where
\(1\leq i\leq n\) and \(1\leq a\leq c\). The \(G\)-action on \(V_c\)
is given by
\[
 (g\underline z)_{i,a}=\underline z_{g^{-1}(i),a}.
\]
Thus \(a\) indexes the copies of the coordinate representation,
called channels.

Fix \(L\geq 2\), positive integers \(c_0=1,c_1,\ldots,c_{L-1}\)
and \(r\geq 1\), and a scalar activation function
\(\sigma:\R\to\R\). For \(1\leq\ell<L\), let
\(A_\ell:V_{c_{\ell-1}}\to V_{c_\ell}\) be affine and
\(G\)-equivariant, meaning that \(A_\ell(g\underline z)=gA_\ell(\underline z)\) for all
\(g\in G\) and \(z\in V_{c_{\ell-1}}\). Define the hidden-layer
map \(\Phi_\ell:V_{c_\ell}\to V_{c_\ell}\) by
\[
 (\Phi_\ell(\underline z))_{i,a}=\sigma(\underline z_{i,a}).
\]
Let \(A_L:V_{c_{L-1}}\to\R^r\) be a linear \(G\)-invariant
readout, meaning that \(A_L(g\underline z)=A_L(\underline z)\). Let
\(\rho:\R^r\to\R\) be an ordinary multilayer perceptron, a
finite composition of affine maps with coordinatewise scalar
activations between them. The associated \emph{first-order
\(G\)-invariant neural network} \(F:\R^n\to\R\) is
\[
 F=\rho\circ A_L\circ\Phi_{L-1}\circ A_{L-1}
       \circ\cdots\circ\Phi_1\circ A_1.
\]
A scalar readout without further layers is included by taking
\(r=1\) and \(\rho=\id_{\R}\). The equivariant hidden layers have
widths \(nc_1,\ldots,nc_{L-1}\), and each \(\Phi_\ell\) commutes
with the \(G\)-action. These identities and invariance of \(A_L\) implies that $F$ is $G$-invariant.
\end{defn}

\begin{defn} We say that the permutation group $G$ has the universality property if for every compact $K\subset\R^n$, every continuous $G$-invariant function $f$ on a $G$-stable compact set containing $K$, and every $\epsilon>0$, some first-order $G$-invariant network $F$ as in Definition~\ref{def:first-order} satisfies
$$\sup_{x\in K}|F(x)-f(x)|<\epsilon.$$
\end{defn}
The most basic example of a permutation group, i.e.~$G=S_n$ has the universality property, see \cite[Section~5]{Maron}. However not all transitive permutation groups have the universality property, in fact we are going to formulate a group-theoretical condition that permutation groups which have the universality property must satisfy. 

\begin{defn} The $2$-closure of a permutation group $G\leq S_n$ is
$$G^{(2)}=\{h\in S_n\mid\text{$(h(i),h(j))$ lies in the $G$-orbit of $(i,j)$ for all $i,j$}\}.$$
It is obviously a subgroup of $S_n$ which contains $G$. Equivalently, $G^{(2)}$ is the automorphism group of the complete directed graph whose ordered pairs are coloured by their $G$-orbits. The group $G$ is \emph{$2$-closed} if $G^{(2)}=G$.
\end{defn}

Our interest in this notion stems from the following easy to prove, but very insightful

\begin{lemma}\label{necc}
If \(G\leq S_n\) has the universality property, then \(G\) is \(2\)-closed.
\end{lemma}
\begin{proof} This is just a slight reformulation of \cite[Section~5, Theorem~3, p.~4370]{Maron}
\end{proof}

Note that if $G\leq S_n$ is a $2$-transitive permutation group, its ordered-pair orbits are the diagonal and the off-diagonal, so its $2$-closure is $S_n$. Therefore a $2$-transitive permutation group which is not equal to the full permutation group does not have the universality property. This class of groups include the alternating groups $A_n$, when $n\geq4$, and the projective linear groups $\mathrm{PSL}_2(\mathbb F_p)\leq S_{p+1}$ when $p$ is an odd prime. The natural converse to Lemma \ref{necc} above is stated explicitly as Conjecture 1 in arXiv v2 of \cite{Maron}:

\begin{conj}[Maron--Fetaya--Segol--Lipman]\label{conj:maron}
Let $G\leq S_n$.  First-order $G$-invariant networks are universal if and
only if $G$ is $2$-closed.
\end{conj}

Note that the published version \cite[Section~5]{Maron} is more cautious, it only retains the necessary condition Lemma \ref{necc} above and discussion of the open classification question, although the abstract still mentioned the conjecture without discussing it further. The main result of this paper is a counterexample to the conjecture above. We need a setup to formulate its exact version. 

\begin{defn} For every positive integer $n$ let $[n]=\{1,2,\ldots,n\}$ be the standard $n$-element set and let $\Omega$ denote the set of unordered pairs of elements of $[6]$. For every unoriented graph $\Gamma$ on the set of vertices $[6]$ we define the edge indicator $\underline v_{\Gamma}\in\mathbb R^{\Omega}$ of $\Gamma$ as the vector whose coordinate for an unordered pair $\{i,j\}\in\Omega$ is $1$, if the pair $\{i,j\}$ is an edge in $\Gamma$, and zero otherwise. We may identify $\Omega$ with $[15]$ by choosing an ordering of its $\binom{6}{2}=15$ elements.
\end{defn}

\begin{notn} Let $C_6$ and $K_3\sqcup K_3$ be the unoriented graphs on the vertices $[6]$ with edges 
$$\{\{1,2\},\{2,3\},\{3,4\},\{4,5\},\{5,6\},\{1,6\}\}$$
and
$$\{\{1,2\},\{1,3\},\{2,3\},\{4,5\},\{4,6\},\{5,6\}\},$$
respectively.  For the sake of simple notation let $\underline x,\underline y$ be the edge indicators of $C_6$ and $K_3\sqcup K_3$, respectively. The action of $S_6$ on $[6]$ induces an action of $S_6$ on $\Omega$; let $G\leq S_{15}$ be the corresponding permutation group. 
\end{notn}

The explicit form of our counterexample is the following

\begin{thm}\label{thm:counterexample} The following holds:
\begin{enumerate}
\item[(i)] the permutation group $G$ is $2$-closed,
\item[(ii)] the vectors $\underline x$ and $\underline y$ lie in distinct $G$-orbits,
\item[(iii)] every first-order $G$-invariant network $F$ satisfies $F(\underline x)=F(\underline y)$.
\end{enumerate}
\end{thm}

By the $G$-invariant version of the Stone-Weierstrass approximation there is a $G$-invariant polynomial $P$ which separates $\underline x$ and $\underline y$. By part $(iii)$ above this function cannot be approximated arbitrarily well on the set $G\underline x\cup G\underline y$, and hence we get that Conjecture \ref{conj:maron} is false. It is easy to exhibit a concrete example of such a polynomial:

\begin{lemma}\label{cubic} The polynomial
$$q(\underline z)=\sum_{1\leq i<j<k\leq6} z_{\{i,j\}}z_{\{i,k\}}z_{\{j,k\}}$$
on $\mathbb R^{\Omega}$ is $G$-invariant, and separates $\underline x$ and $\underline y$. 
\end{lemma}

This theorem and its proof was found by conversations with the Astra 6.0 model of Chat GPT. In fact after an initial inquiry to get a feel for the problem, the author suspected the conjecture is likely to be false, and directly asked the LLM to provide a counterexample which it did in one minute and 54 seconds. Further conversations, whose aim was to identify the potential source of the construction and the proof found, connected the counterexample to the pair of graphs used by Dell, Grohe, and Rattan \cite[Example~11]{DGR} and to the obstruction to universality for order-two invariant graph networks proved by Chen et al.\
\cite[Theorem~7]{Chen}. We rewrote the original manuscript to reflect this fact. 

\begin{cont} The next section proves Theorem~\ref{thm:counterexample} and Lemma~\ref{cubic}. The proofs of parts $(i)$ and $(ii)$ and of Lemma~\ref{cubic} are fairly straightforward graph theory. For the proof of part $(iii)$, the core of the argument, we first recall the definition of order two invariant graph networks, state \cite[Theorem~7]{Chen}, then we realise each component of the invariant readout of a first-order \(G\)-invariant network by a scalar-readout order-two invariant graph network, thereby reducing our theorem to theirs. We also try to identify the potential source of these arguments, and
speculate how some of the arguments were found by the LLM via analogies. 

\end{cont}

\begin{ackn} The author acknowledges that this paper was developed via conversations with ChatGPT, but he thoroughly reviewed and revised the manuscript, and takes full responsibility for the final version of the paper. 
\end{ackn}

\section{The counterexample}

\begin{defn} We define the triangular graph $T(6)$ to be the graph which has vertex set
$\Omega$, and in which two distinct $e,f\in\Omega$ are adjacent if and only if $|e\cap f|=1$. 
\end{defn}

\begin{lemma} The permutation group $G^{(2)}$ is the automorphism group of $T(6)$. 
\end{lemma}

\begin{proof} Since $S_6$ is $6$-transitive by definition, the permutation group $G$ maps an ordered pair $(e,f)$ of elements of $\Omega$ to another $(e',f')$ if and only if $|e\cap f|=|e'\cap f'|$. Therefore the orbits of $G$ on ordered pairs $(e,f)$ of elements of $\Omega$
are indexed by $|e\cap f|\in\{0,1,2\}$. The firts case corresponds to $e\cap f=\emptyset$, the last when $e=f$, so an automorphism of $T(6)$ maps the orbits of $G$ into themselves. 
\end{proof}

\begin{lemma} The cliques of size five in $T(6)$ are exactly the six stars
$$\mathcal S_i=\{e\in\Omega\mid i\in e\}.$$
\end{lemma}
\begin{proof} Indeed, a pairwise intersecting family containing $\{a,b\}$ and $\{a,c\}$ either consists of edges through $a$ or contains $\{b,c\}$. In the latter case any member
must be one of those three edges. 
\end{proof}

\begin{lemma} Part (i) of Theorem~\ref{thm:counterexample} holds. 
\end{lemma}

\begin{proof} Let \(g\in\operatorname{Aut}(T(6))\). Since the cliques of size
five are exactly the six stars, there is a permutation
\(\pi\in S_6\) such that \(g(\mathcal S_i)=\mathcal S_{\pi(i)}\)
for each \(i\in[6]\). For distinct \(i,j\in[6]\), the intersection
\(\mathcal S_i\cap\mathcal S_j\) is the singleton \(\{\{i,j\}\}\).
Since \(g\) is a bijection on \(\Omega\), it preserves
intersections of vertex sets. Therefore
\[
 \{g(\{i,j\})\}
 =g(\mathcal S_i\cap\mathcal S_j)
 =g(\mathcal S_i)\cap g(\mathcal S_j)
 =\mathcal S_{\pi(i)}\cap\mathcal S_{\pi(j)}
 =\{\{\pi(i),\pi(j)\}\}.
\]
Thus \(g(\{i,j\})=\{\pi(i),\pi(j)\}\) for every unordered pair
\(\{i,j\}\), which is exactly the action induced by \(\pi\) on
\(\Omega\). Hence \(g\in G\). Conversely, every element of \(G\)
preserves adjacency in \(T(6)\), since relabeling preserves the
size of the intersection of two pairs. It follows that
\(G^{(2)}=\operatorname{Aut}(T(6))=G\).
\end{proof}

\begin{rem} The same argument of recovering the underlying labels of a
triangular graph \(T(q)\) from its cliques of size \(q-1\) appears
in \cite{dRJ}.
\end{rem}

\begin{lemma} Part (ii) of Theorem~\ref{thm:counterexample} holds. 
\end{lemma}
\begin{proof} Note that two edge indicators are in the same $G$-orbit if and only if the corresponding graphs are isomorphic. The first graph $C_6$ is a single $6$-cycle, so it is connected, while the second graph $K_3\sqcup K_3$ is the disjoint union of two $3$-cycles, so it is disconnected. Therefore their edge indicators lie in different $G$-orbits.
\end{proof}

\begin{defn}\label{def:order-two} Let \(m\geq 1\). For each positive integer \(c\), let
\(W_c=(\R^{m\times m})^c\). The entries of a tensor \(X\in W_c\) are indexed by ordered vertex pairs \((i,j)\), including \(i=j\), and by channels \(a\). The group \(S_m\) acts by simultaneous permutation of the row and column indices in every channel:
\[
 (\pi X)_{ij,a}=X_{\pi^{-1}(i),\pi^{-1}(j),a}
 \qquad (\pi\in S_m).
\]
Fix \(T\geq 1\), positive integers \(b_0,\ldots,b_T\), and a
scalar activation function \(\sigma:\R\to\R\).
For \(1\leq\ell\leq T\), let
\(B_\ell:W_{b_{\ell-1}}\to W_{b_\ell}\) be affine and
\(S_m\)-equivariant, so \(B_\ell(\pi X)=\pi B_\ell(X)\).
For \(1\leq\ell<T\), let
\(\Psi_\ell:W_{b_\ell}\to W_{b_\ell}\) act entrywise by
\[
 (\Psi_\ell(X))_{ij,a}=\sigma(X_{ij,a}).
\]
Let \(h:W_{b_T}\to\R\) be a linear readout satisfying
\(h(\pi X)=h(X)\) for every $\pi\in S_m$, and let \(\eta:\R\to\R\) be an ordinary
multilayer perceptron or the identity map. The associated
\emph{order-two invariant graph network} \(\mathcal F:W_{b_0}\to\R\)
is
\[
 \mathcal F=\eta\circ h\circ B_T\circ\Psi_{T-1}\circ B_{T-1}
       \circ\cdots\circ\Psi_1\circ B_1.
\]
For \(T=1\) this means \(\mathcal F=\eta\circ h\circ B_1\).
\end{defn}

\begin{thm}[Chen--Villar--Chen--Bruna]
\label{thm:chen-regular}
Let \(H_1\) and \(H_2\) be nonisomorphic simple undirected graphs
on \([m]=\{1,\ldots,m\}\), both regular of degree \(d\).
For \(j=1,2\), let \(M_j\in\{0,1\}^{m\times m}\) be the
adjacency matrix of \(H_j\), with zero diagonal and
\((M_j)_{uv}=1\) exactly when \(\{u,v\}\) is an edge of \(H_j\).
Then every order-two invariant graph network \(\mathcal F\)
of Definition~\ref{def:order-two} with \(b_0=1\) satisfies
\[
 \mathcal F(M_1)=\mathcal F(M_2).
\]
\end{thm}

\begin{proof}
This is \cite[Section~5.1, Theorem~7, p.~6]{Chen}, with the architecture
specified in \cite[Appendix~E.1, Definitions~4 and~5]{ChenFull}.
\end{proof}

\begin{lemma}\label{lem:indistinguishability}
Part~\textup{(iii)} of Theorem~\ref{thm:counterexample} holds.
\end{lemma}

\begin{proof}
Fix a first-order \(G\)-invariant network \(F\) as in
Definition~\ref{def:first-order}. We will construct a network in
the scalar-readout model of Definition~\ref{def:order-two} for
each of the \(r\) components of \(A_L\). Together, these
networks recover the entire input to \(\rho\).

Write \(V_c=(\R^\Omega)^c\) and take \(W_c=(\R^{6\times6})^c\).
The action of \(S_6\) on \(V_c\) is through its induced action
\(G\) on \(\Omega\). Define \(I_c:V_c\to W_c\) and
\(P_c:W_c\to V_c\) by
\[
 (I_c z)_{ij,a}=
 \begin{cases}
 z_{\{i,j\},a}, & i\ne j,\\
 0, & i=j,
 \end{cases}
 \qquad
 (P_c M)_{\{i,j\},a}
   =\frac{M_{ij,a}+M_{ji,a}}{2}\quad(i\ne j).
\]
These maps are linear and \(S_6\)-equivariant. Indeed, relabeling
the unordered pair \(\{i,j\}\) relabels the two matrix entries
\((i,j)\) and \((j,i)\) together, and the diagonal is preserved
under relabeling. In particular, \(P_c I_c=\id_{V_c}\).

In order to construct the matrix networks, set \(T=L\), set \(b_\ell=c_\ell\)
for \(0\leq\ell<L\), and set \(b_L=c_{L-1}\). For
\(1\leq\ell<L\), take the affine layer
\[
 B_\ell=I_{c_\ell}\circ A_\ell\circ P_{c_{\ell-1}}
       :W_{b_{\ell-1}}\longrightarrow W_{b_\ell}.
\]
It is \(S_6\)-equivariant by equivariance of the three maps.
Use the same scalar activation \(\sigma\) entrywise in each
\(\Psi_\ell\). The final affine layer
\(B_L=\id_{W_{c_{L-1}}}\) is equivariant and occupies the
final affine slot in Definition~\ref{def:order-two}, so each
of \(B_1,\ldots,B_{L-1}\) is followed by an activation.

For \(z\in V_{c_\ell}\) one has
\(P_{c_\ell}\Psi_\ell I_{c_\ell}(z)=\Phi_\ell(z)\), since each
off-diagonal pair of entries has the same value after applying
\(\sigma\). The projection uses only off-diagonal entries,
including when \(\sigma(0)\ne0\). Thus at every hidden layer,
\[
 P_{c_\ell}\circ\Psi_\ell\circ B_\ell
    =\Phi_\ell\circ A_\ell\circ P_{c_{\ell-1}}.
\]
Applying this identity successively shows that the projected
matrix features for input \(M\in W_1\) are the original features
for input \(P_1M\).

Write \(A_L=(r_1,\ldots,r_r)\), where each \(r_j\) is a linear
\(G\)-invariant functional on \(V_{c_{L-1}}\). For
\(1\leq j\leq r\), choose the readout
\(h_j=r_j\circ P_{c_{L-1}}\) and \(\eta=\id_\R\).
The readout is linear and \(S_6\)-invariant by equivariance of
\(P_{c_{L-1}}\) and invariance of \(r_j\). The preceding layer,
activation, and readout checks show that the resulting
\(\mathcal F_j\) is an order-two invariant graph network with
\(b_0=1\). If \(U=\Phi_{L-1}\circ A_{L-1}\circ\cdots
\circ\Phi_1\circ A_1\) denotes the original hidden feature map,
then
\[
 \mathcal F_j(M)=r_j\bigl(U(P_1M)\bigr),\qquad
 \rho\bigl(\mathcal F_1(M),\ldots,\mathcal F_r(M)\bigr)=F(P_1M).
\]
In particular, the latter expression agrees with \(F(z)\) on
every embedded input \(M=I_1z\). For a scalar readout (\(r=1\)),
one can take \(\eta=\rho\) in a single order-two invariant graph
network to obtain this equality directly. With a vector-valued
readout, the same matrix layers, followed by \(A_L\circ P_{c_{L-1}}\)
and \(\rho\), realize \(F\circ P_1\) as a single network in the
vector-readout version of the architecture.

Now \(I_1\underline x\) and \(I_1\underline y\) are the adjacency
matrices of the two nonisomorphic \(2\)-regular graphs in the
example. Theorem~\ref{thm:chen-regular} gives equal values for
each \(\mathcal F_j\) on these matrices. Applying \(\rho\) to the
common vector of readout values gives
\(F(\underline x)=F(\underline y)\).
\end{proof}

\begin{proof}[Proof of Lemma~\ref{cubic}]
The action of \(G\) permutes the summands of \(q\) by permuting
the three-element subsets of \([6]\). Hence \(q\) is \(G\)-invariant.
On the edge indicator of a graph, each summand is \(1\) exactly
when its three vertices form a triangle. Thus
\(q(\underline x)=0\) and \(q(\underline y)=2\).
\end{proof}

\begin{rem} Dell, Grohe, and Rattan use \(C_6\) and \(K_3\sqcup K_3\) to illustrate the failure of colour refinement on the original six-vertex graphs \cite[Section~4, Example~11, p.~40:10]{DGR}. Colour refinement is a process which starts with each vertex coloured the same colour, then updates each vertex using its current colour and the multiset of its neighbours' colours. All six vertices in either \(C_6\) or \(K_3\sqcup K_3\) see two neighbours of the same colour in every round, so the colour counts agree throughout. This process, which is invariant under graph isomorphisms, and hence under the action of $S_6$, fails to distinguish the two graphs. We can think of this process as a toy model of the neural networks in Conjecture \ref{conj:maron}, and this simple observation of Dellet al.\ analogous to our proof of Theorem \ref{thm:counterexample}.  Moreover by \cite[Theorem~1]{DGR}, the original six-vertex graphs have equal homomorphism counts from every tree. However the polynomial \(q\) counts triangles, the simplest graph which is not a tree, and give different numbers for these graph. The latter could be the possible source of the construction of the polynomial $q$ in Lemma \ref{cubic} by the LLM. 
\end{rem}

\end{document}